\documentclass[journal,twoside,web]{ieeecolor}
\usepackage{generic}
\usepackage{cite}
\usepackage{amsmath,amssymb,amsfonts}
\usepackage{algorithmic}
\usepackage{graphicx}
\usepackage{textcomp}
\usepackage{array}
\usepackage{xcolor}
\usepackage{quantikz}
\definecolor{pkmtealfill}{RGB}{205,247,231}
\definecolor{pkmteal}{RGB}{0,125,113}
\definecolor{pkmplumfill}{RGB}{220,202,250}
\definecolor{pkmplum}{RGB}{103,55,168}
\newtheorem{definition}{Definition}
\newtheorem{theorem}{Theorem}
\newtheorem{corollary}[theorem]{Corollary}
\def\BibTeX{{\rm B\kern-.05em{\sc i\kern-.025em b}\kern-.08em
    T\kern-.1667em\lower.7ex\hbox{E}\kern-.125emX}}
\begin{document}
\title{PKET: A Transformer with Photonic Kernel Self-Attention for Rotating Machinery Fault Diagnosis}
\author{\centerline{Ren-Xin Zhao}\thanks{Ren-Xin Zhao is with the School of Computer Science, Xiangtan University (e-mail: rxz@alu.hdu.edu.cn).}}

\maketitle

\begin{abstract}
Rotating-machinery fault diagnosis is challenged by interference and noise that mask weak fault signatures, speed-dependent changes that increase intra-class variability, and differing operating conditions between training and test data that can induce distribution shifts. To address this problem, a Photonic Kernel Self-Attention Mechanism (PKSAM) is proposed and incorporated into a Transformer encoder to construct a Photonic Kernel Enhanced Transformer (PKET). PKSAM uses a shared query/key projection and a trainable photonic feature map. The photonic kernel self-attention score is the photonic query-key inner product, with the return-event probability defining each scalar kernel value; the pairwise values form a kernel Gram matrix that is positive semidefinite under exact kernel probabilities. PKSAM row-normalizes the kernel Gram matrix to produce nonnegative attention weights and applies them to value vectors for aggregation. Five experiments on CWRU, JNU, MFPT, SEU, and UConn comprise a parameter-matched comparison, a held-out operating-condition evaluation, a noise-robustness evaluation under additive signal noise and photonic phase perturbation, different proportions of labeled training groups, and component ablations. In the parameter-matched comparison, PKET achieves the highest average macro-F1 of $0.9284\pm0.0689$, whereas the quantum self-attention baseline obtains a higher average macro-F1 in the held-out operating-condition evaluation, $0.6433\pm0.2728$ versus $0.6191\pm0.3198$ for PKET. PKET also achieves the highest macro-F1 at signal-to-noise ratios of 20 dB and 10 dB and across proportions of labeled training groups from 10\% to 100\%. These results demonstrate that PKSAM provides a new research and practical approach for fault diagnosis of rotating machinery.
\end{abstract}


\section{Introduction}
\IEEEPARstart{V}{ibration}-based fault diagnosis of rotating machinery aims to identify machine conditions from measured vibration signals. However, these signals contain not only fault-related responses but also signal components originating from other mechanical components and disturbances introduced along the transmission paths \cite{1}. For example, in compound bearing faults, interference from gear meshing components and noise may mask weak bearing fault frequencies \cite{2,3}. Under variable-speed operating conditions, this masking effect may become more pronounced due to speed-dependent shifts in bearing characteristic frequencies \cite{4,5,6}, spectral overlap, and amplitude modulation \cite{7}. When interference and speed variations alter the signal characteristics associated with the same fault, intra-class variability increases, while the discriminability between different fault conditions may decrease \cite{8}. More specifically, when the operating conditions represented by the training and test data differ, these variations can induce distribution shifts, thereby challenging the generalization capability of diagnostic models under previously unseen operating conditions \cite{9,10}. Under variable-speed conditions, directly training a transfer learning model, such as ResNet-50, on raw signals may result in a training accuracy of less than 60\%, as the inputs remain affected by speed variations \cite{11}. In contrast, correcting the amplitude modulation caused by rotational speed changes improves the diagnostic accuracy by 34.7\% \cite{12}. Therefore, how to retain weak features related to faults and reduce their sensitivity to changes in operating conditions has become an urgent issue in fault diagnosis \cite{13}.

The solutions to the above challenges can be roughly divided into three technical routes. First, the target-free causal-gated domain-generalization method alleviates distribution shifts under unknown operating conditions by learning stable fault representations across operating domains \cite{14,15}. Second, the Teager energy operator-informed shrinkage residual network emphasizes impulsive fault-related components and suppresses background noise, helping preserve weak fault signatures under low signal-to-noise conditions \cite{16}. Third, the synergy-driven time-frequency adversarial network characterizes fault characteristic frequencies by jointly exploiting temporal and spectral information under variable-speed conditions \cite{17}. However, the above three technical approaches still require trainable pairwise criteria to distinguish fault-related differences from those caused by speed and noise, as well as a long-range context aggregation mechanism between input-related signal segments. These two requirements can be met by the Photonic Kernel Method (PKM) and the Transformer, respectively.

On the one hand, PKM provides a trainable photonic criterion for distinguishing the above differences. First, PKM encodes vibration features containing fault response and background interference into photonic states, and transforms the differences between the two sets of features into continuous similarity through photonic-state overlap, so that the subtle differences carried by weak fault responses can participate in pairwise comparisons \cite{18,19,20}. Secondly, PKM can adjust the sensitivity of the aforementioned similarity to feature differences by regulating photonic coding parameters, providing an adjustable scale for comparing amplitude and spectral differences caused by both speed modulation and fault variations \cite{21}. Thirdly, PKM can train the adjustable similarity using fault diagnosis targets, making the adjustment of the comparison scale constrained by fault category information, providing a categorical basis for identifying similar faults under changing operating conditions and distinguishing different fault states \cite{22}. Therefore, PKM combines measurable similarity between photonic states, an adjustable comparison scale, and fault category constraints, providing clear pairwise criteria for evaluating the consistency and separability of fault features under changes in speed and disturbance.
On the other hand, Transformer provides a direct way to establish a long-range context aggregation mechanism between input-related signal segments \cite{23}. First, the Transformer establishes the correlation between vibration signal segments at different locations through self-attention, enabling fault responses that are far apart to participate in the diagnosis together, supplementing the limited fault information in local signal segments \cite{24}. Second, the Transformer adjusts the weights of the above cross-segment correlations according to the current input, so that the contribution of different signal segments to the diagnostic results can be adjusted with the changes in vibration characteristics caused by rotational speed and disturbance \cite{25}. Third, the Transformer aggregates the information of each signal segment based on these correlation weights, and jointly represents the local fault mode with the global time features, providing contextual support for the identification of weak faults in the background of noise \cite{26,27}. Therefore, the Transformer combines cross-segment correlation, input-related weight allocation and global information aggregation to provide a long-range contextual mechanism for integrating fault information scattered in different signal segments under changes in rotational speed and disturbance \cite{28}.

Inspired by the above two aspects, it is easy to consider the following questions:
\begin{enumerate}
\item Can PKM be integrated with the self-attention mechanism of Transformer to construct a new model that combines pairwise discrimination and long-range information aggregation capabilities?
\item What is the mechanism by which this novel attention mechanism is integrated into Transformer?
\item How are the fault diagnosis performance, generalization to held-out operating conditions and noise robustness of the new model?
\end{enumerate}

To address these questions, the main contributions are summarized as follows.

\begin{itemize}
\item The Photonic Kernel Self-Attention Score (PKSAS) computes photonic query-key inner products, yielding kernel values that form a positive-semidefinite kernel Gram matrix under exact probabilities; the Photonic Kernel Self-Attention Mechanism (PKSAM) row-normalizes this matrix into attention weights and applies them to value vectors.

\item The Photonic Kernel Enhanced Transformer (PKET) integrates PKSAM into a Transformer encoder for rotating-machinery fault diagnosis.

\item Five experiments include a parameter-matched comparison with classical and quantum Transformer baselines, a held-out operating-condition evaluation, a noise-robustness evaluation, tests across proportions of labeled training groups, component ablations, and GPU simulation time on CWRU \cite{29}, JNU \cite{30}, MFPT \cite{31}, SEU \cite{32}, and UConn \cite{33}.
\end{itemize}

The remainder of this paper is organized as follows. Section \ref{sec2} presents the mathematical principles of the Transformer and the foundations of PKM. Section \ref{sec3} formulates PKSAM and presents the PKET architecture. Section \ref{sec4} describes the datasets and experimental settings and analyzes the results of the five experiments. Section \ref{sec5} concludes the paper.

\section{Preliminaries}\label{sec2}

\subsection{Transformer}
First, the Transformer represents an input sample as $n$ ordered tokens. Its embedding layer maps token $i$ to a content vector $E_i\in\mathbb{R}^{d}$, and positional encoding $P_i$ is added to retain token order, producing the input sequence
\begingroup
\setlength{\abovedisplayskip}{3pt}
\setlength{\belowdisplayskip}{3pt}
\begin{equation}\label{input}
\mathbf{In}=(X_1,\ldots,X_n),
\end{equation}
\endgroup
where $X_i=E_i+P_i\in\mathbb{R}^{d}$.
Second, for each head $h$, learned projections form the query $q_i^{(h)}=W_Q^{(h)}X_i$ at destination $i$ and the key $k_j^{(h)}=W_K^{(h)}X_j$ at source $j$, with $W_Q^{(h)},W_K^{(h)}\in\mathbb{R}^{d_k\times d}$. Let $Q^{(h)},K^{(h)}\in\mathbb{R}^{n\times d_k}$ stack these query and key vectors row-wise. Their pairwise scaled dot products form the score matrix, where $s_{ij}^{(h)}=S_{ij}^{(h)}$ measures the compatibility of destination $i$ with source $j$ and $\sqrt{d_k}$ controls its scale, computed as $S^{(h)}=Q^{(h)}(K^{(h)})^{\mathrm{T}}/\sqrt{d_k}$ \cite{34}.
Third, each source token is projected to a value $V_j^{(h)}=W_V^{(h)}X_j$ using $W_V^{(h)}\in\mathbb{R}^{d_v\times d}$; stacking these row-wise gives $V^{(h)}\in\mathbb{R}^{n\times d_v}$. Using these scaled scores, row-wise softmax converts them into source weights, which multiply the value matrix. Concatenating the resulting head sequences over $h=1,\ldots,H$ and applying $W^O\in\mathbb{R}^{d\times Hd_v}$ gives the Multi-Head Attention (MHA) output sequence:
\begin{equation}\label{transformer_multihead}
\operatorname{MHA}(\mathbf{In})
=\operatorname{Concat}_{h}\![
\operatorname{softmax}_{\mathrm{row}}\!(S^{(h)})V^{(h)}](W^O)^{\mathrm{T}},
\end{equation}
where $H$ is the number of heads and $d_v$ is the value width. Therefore, the attention sublayer maps the input sequence to $n$ context vectors, each combining information from all source positions according to its destination-specific weights. The Transformer encoder adds these outputs to the input and applies layer normalization, then applies a Feed-Forward Network (FFN) independently to each token and again performs residual addition and layer normalization. The residual operation is $\mathcal{R}(H,Z)=\operatorname{LayerNorm}(H+Z)$, giving $H^{(1)}=\mathcal{R}(\mathbf{In},\operatorname{MHA}(\mathbf{In}))$. The FFN expands each token from width $d$ to $d_{\mathrm{ff}}$, applies ReLU, and projects it back, $\operatorname{FFN}(u)=W_2\operatorname{ReLU}(W_1u+b_1)+b_2$, where $W_1\in\mathbb{R}^{d_{\mathrm{ff}}\times d}$, $W_2\in\mathbb{R}^{d\times d_{\mathrm{ff}}}$, and $b_1,b_2$ are learned parameters. The block output is $H^{(2)}=\mathcal{R}(H^{(1)},\operatorname{FFN}(H^{(1)}))$; the resulting $n$ tokens retain width $d$ and proceed to the next encoder layer or task-specific output mapping. This separation between pairwise score construction and value aggregation provides a basis for introducing photonic kernel similarities into the attention mechanism.

\subsection{Photonic Kernel Method}
\begin{figure*}[!h]
\centering
\resizebox{\textwidth}{!}{%
\begin{quantikz}[row sep={0.83cm,between origins},column sep=0.24cm]
\lstick{$|s_1\rangle$} & \gate[style={fill=pkmtealfill,draw=none,minimum width=0.88cm,minimum height=0.42cm,text width=0.88cm,align=center,inner sep=1pt}]{PS} & \gate[2,style={fill=pkmplumfill,draw=none,minimum width=0.88cm,minimum height=0.72cm,text width=0.88cm,align=center,inner sep=1pt}]{BS} & \qw & \qw & \qw & \gate[style={fill=pkmtealfill,draw=none,minimum width=0.88cm,minimum height=0.42cm,text width=0.88cm,align=center,inner sep=1pt}]{PS} & \gate[2,style={fill=pkmplumfill,draw=none,minimum width=0.88cm,minimum height=0.72cm,text width=0.88cm,align=center,inner sep=1pt}]{BS} & \qw & \qw & \qw & \qw & \qw & \qw & \gate[2,style={fill=pkmplumfill,draw=none,minimum width=0.88cm,minimum height=0.72cm,text width=0.88cm,align=center,inner sep=1pt}]{BS^\dagger} & \gate[style={fill=pkmtealfill,draw=none,minimum width=0.88cm,minimum height=0.42cm,text width=0.88cm,align=center,inner sep=1pt}]{PS^\dagger} & \qw & \qw & \qw & \gate[2,style={fill=pkmplumfill,draw=none,minimum width=0.88cm,minimum height=0.72cm,text width=0.88cm,align=center,inner sep=1pt}]{BS^\dagger} & \gate[style={fill=pkmtealfill,draw=none,minimum width=0.88cm,minimum height=0.42cm,text width=0.88cm,align=center,inner sep=1pt}]{PS^\dagger} & \meter{} \\
\lstick{$|s_2\rangle$} & \gate[style={fill=pkmtealfill,draw=none,minimum width=0.88cm,minimum height=0.42cm,text width=0.88cm,align=center,inner sep=1pt}]{PS} & & \gate[2,style={fill=pkmplumfill,draw=none,minimum width=0.88cm,minimum height=0.72cm,text width=0.88cm,align=center,inner sep=1pt}]{BS} & \qw & \qw & \gate[style={fill=pkmtealfill,draw=none,minimum width=0.88cm,minimum height=0.42cm,text width=0.88cm,align=center,inner sep=1pt}]{PS} & & \gate[2,style={fill=pkmplumfill,draw=none,minimum width=0.88cm,minimum height=0.72cm,text width=0.88cm,align=center,inner sep=1pt}]{BS} & \qw & \qw & \qw & \qw & \gate[2,style={fill=pkmplumfill,draw=none,minimum width=0.88cm,minimum height=0.72cm,text width=0.88cm,align=center,inner sep=1pt}]{BS^\dagger} & & \gate[style={fill=pkmtealfill,draw=none,minimum width=0.88cm,minimum height=0.42cm,text width=0.88cm,align=center,inner sep=1pt}]{PS^\dagger} & \qw & \qw & \gate[2,style={fill=pkmplumfill,draw=none,minimum width=0.88cm,minimum height=0.72cm,text width=0.88cm,align=center,inner sep=1pt}]{BS^\dagger} & & \gate[style={fill=pkmtealfill,draw=none,minimum width=0.88cm,minimum height=0.42cm,text width=0.88cm,align=center,inner sep=1pt}]{PS^\dagger} & \meter{} \\
\lstick{$|s_3\rangle$} & \gate[style={fill=pkmtealfill,draw=none,minimum width=0.88cm,minimum height=0.42cm,text width=0.88cm,align=center,inner sep=1pt}]{PS} & \qw & & \qw & \qw & \gate[style={fill=pkmtealfill,draw=none,minimum width=0.88cm,minimum height=0.42cm,text width=0.88cm,align=center,inner sep=1pt}]{PS} & \qw & & \qw & \qw & \qw & & \qw & \qw & \gate[style={fill=pkmtealfill,draw=none,minimum width=0.88cm,minimum height=0.42cm,text width=0.88cm,align=center,inner sep=1pt}]{PS^\dagger} & \qw & \qw & & \qw & \gate[style={fill=pkmtealfill,draw=none,minimum width=0.88cm,minimum height=0.42cm,text width=0.88cm,align=center,inner sep=1pt}]{PS^\dagger} & \meter{} \\
\lstick{$\vdots$} & \qw & \qw & \push{\cdots} & \qw & \qw & \qw & \qw & \push{\cdots} & \qw & \qw & \push{\cdots} & \qw & \qw & \qw & \qw & \push{\cdots} & \qw & \qw & \qw & \qw & \qw \\
\lstick{$|s_{m-2}\rangle$} & \gate[style={fill=pkmtealfill,draw=none,minimum width=0.88cm,minimum height=0.42cm,text width=0.88cm,align=center,inner sep=1pt}]{PS} & \qw & \qw & \qw & \qw & \gate[style={fill=pkmtealfill,draw=none,minimum width=0.88cm,minimum height=0.42cm,text width=0.88cm,align=center,inner sep=1pt}]{PS} & \qw & \qw & \qw & \qw & \qw & \qw & \qw & \qw & \gate[style={fill=pkmtealfill,draw=none,minimum width=0.88cm,minimum height=0.42cm,text width=0.88cm,align=center,inner sep=1pt}]{PS^\dagger} & \qw & \qw & \qw & \qw & \gate[style={fill=pkmtealfill,draw=none,minimum width=0.88cm,minimum height=0.42cm,text width=0.88cm,align=center,inner sep=1pt}]{PS^\dagger} & \meter{} \\
\lstick{$|s_{m-1}\rangle$} & \gate[style={fill=pkmtealfill,draw=none,minimum width=0.88cm,minimum height=0.42cm,text width=0.88cm,align=center,inner sep=1pt}]{PS} & \qw & \qw & \qw & \gate[2,style={fill=pkmplumfill,draw=none,minimum width=0.88cm,minimum height=0.72cm,text width=0.88cm,align=center,inner sep=1pt}]{BS} & \gate[style={fill=pkmtealfill,draw=none,minimum width=0.88cm,minimum height=0.42cm,text width=0.88cm,align=center,inner sep=1pt}]{PS} & \qw & \qw & \qw & \gate[2,style={fill=pkmplumfill,draw=none,minimum width=0.88cm,minimum height=0.72cm,text width=0.88cm,align=center,inner sep=1pt}]{BS} & \gate[2,style={fill=pkmplumfill,draw=none,minimum width=0.88cm,minimum height=0.72cm,text width=0.88cm,align=center,inner sep=1pt}]{BS^\dagger} & \qw & \qw & \qw & \gate[style={fill=pkmtealfill,draw=none,minimum width=0.88cm,minimum height=0.42cm,text width=0.88cm,align=center,inner sep=1pt}]{PS^\dagger} & \gate[2,style={fill=pkmplumfill,draw=none,minimum width=0.88cm,minimum height=0.72cm,text width=0.88cm,align=center,inner sep=1pt}]{BS^\dagger} & \qw & \qw & \qw & \gate[style={fill=pkmtealfill,draw=none,minimum width=0.88cm,minimum height=0.42cm,text width=0.88cm,align=center,inner sep=1pt}]{PS^\dagger} & \meter{} \\
\lstick{$|s_m\rangle$} & \gate[style={fill=pkmtealfill,draw=none,minimum width=0.88cm,minimum height=0.42cm,text width=0.88cm,align=center,inner sep=1pt}]{PS} & \qw & \qw & \qw & & \gate[style={fill=pkmtealfill,draw=none,minimum width=0.88cm,minimum height=0.42cm,text width=0.88cm,align=center,inner sep=1pt}]{PS} & \qw & \qw & \qw & & & \qw & \qw & \qw & \gate[style={fill=pkmtealfill,draw=none,minimum width=0.88cm,minimum height=0.42cm,text width=0.88cm,align=center,inner sep=1pt}]{PS^\dagger} & & \qw & \qw & \qw & \gate[style={fill=pkmtealfill,draw=none,minimum width=0.88cm,minimum height=0.42cm,text width=0.88cm,align=center,inner sep=1pt}]{PS^\dagger} & \meter{}
\end{quantikz}}
\caption{The photonic fidelity-kernel circuit for $m$ modes. Each $B_{\ell}$ applies adjacent-mode gates in the order $BS_1^{(\ell)},BS_2^{(\ell)},\ldots,BS_{m-1}^{(\ell)}$. The diagram shows the first two and final adjacent pairs, with intervening modes and gates abbreviated by ellipses. The $\mathbf{x}$-dependent feature map is followed by the $\mathbf{y}$-dependent adjoint in reverse gate order. PNR detection is performed at every output mode, and the return-event probability is given by \eqref{photonic_kernel}.}
\label{fig:PKM_fidelity_circuit}
\end{figure*}
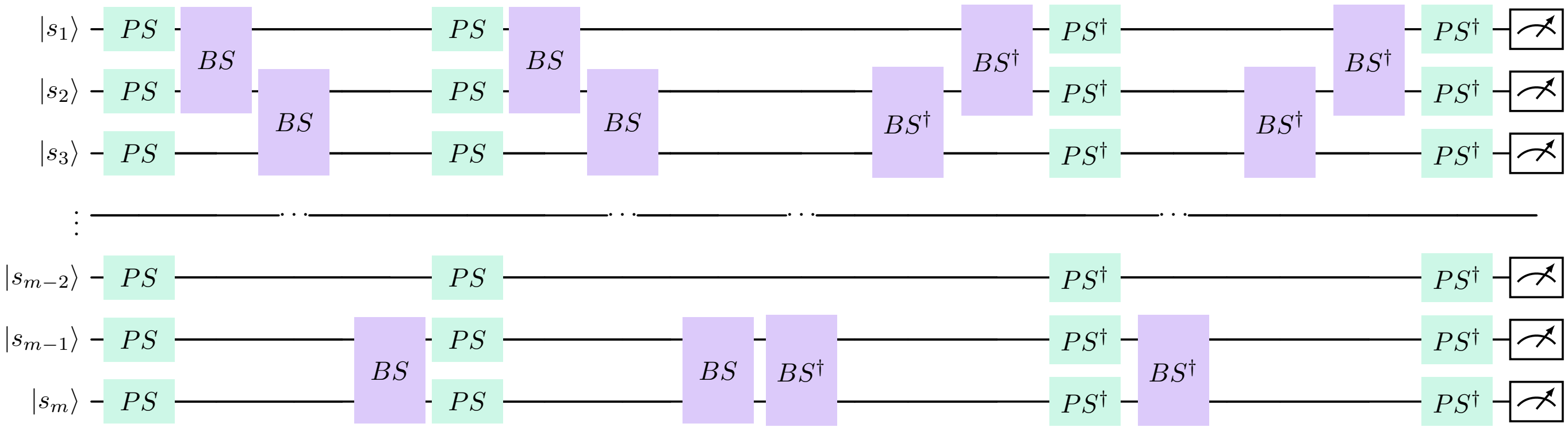

Let $|\mathbf{s}\rangle=|s_1,\ldots,s_m\rangle$ be a fixed, normalized $m$-mode Fock input, with $s_r\in\mathbb{N}_0$. A feature vector $\mathbf{x}\in\mathbb{R}^{d}$ is encoded by the unitary feature map as $|\phi_{\boldsymbol{\vartheta}}(\mathbf{x})\rangle=U_{\boldsymbol{\vartheta}}(\mathbf{x})|\mathbf{s}\rangle$. The corresponding photonic projector is $\rho_{\boldsymbol{\vartheta}}(\mathbf{x})=|\phi_{\boldsymbol{\vartheta}}(\mathbf{x})\rangle\langle\phi_{\boldsymbol{\vartheta}}(\mathbf{x})|$.
To compare $\mathbf{x}$ and $\mathbf{y}$, the circuit applies the feature map for $\mathbf{x}$, followed by the adjoint feature map for $\mathbf{y}$. Photon-Number-Resolving (PNR) detection at every output mode returns an occupation vector $\mathbf{t}$. The event $\mathbf{t}=\mathbf{s}$ is the return event, and its probability is the scalar kernel value (the photonic fidelity kernel) for the pair:
\begingroup
\setlength{\abovedisplayskip}{3pt}
\setlength{\belowdisplayskip}{3pt}
\begin{equation}\label{photonic_kernel}
k_{\boldsymbol{\vartheta}}(\mathbf{x},\mathbf{y})=|\langle\mathbf{s}|U_{\boldsymbol{\vartheta}}^{\dagger}(\mathbf{y})U_{\boldsymbol{\vartheta}}(\mathbf{x})|\mathbf{s}\rangle|^2,
\end{equation}
\endgroup
where $U_{\boldsymbol{\vartheta}}$ is the trainable photonic feature map.
For $m$ modes, a Phase Shifter (PS) on mode $r$ is $PS_r(\varphi)=\exp(i\varphi\hat{n}_r)$, where $\hat{n}_r=\hat{a}_r^{\dagger}\hat{a}_r$. A Beam Splitter (BS) coupling modes $r$ and $r+1$ is denoted by $BS_r$. Let $\alpha_{\ell r}^{x}=\varphi_{\ell r}(\mathbf{x})$ and $\alpha_{\ell r}^{y}=\varphi_{\ell r}(\mathbf{y})$, and define $P_{\ell}(\mathbf{x})=\prod_{r=1}^{m}PS_r(\alpha_{\ell r}^{x})$ and $B_{\ell}=BS_{m-1}^{(\ell)}\cdots BS_2^{(\ell)}BS_1^{(\ell)}$, where $BS_r^{(\ell)}$ denotes the BS on modes $r$ and $r+1$ in layer $\ell$. The feature map is $U_{\boldsymbol{\vartheta}}(\mathbf{x})=B_2P_2(\mathbf{x})B_1P_1(\mathbf{x})$. Thus, each BS sequence couples neighboring pairs in the order $(1,2),(2,3),\ldots,(m-1,m)$, and each additional mode adds one neighboring pair. As shown in Fig.~\ref{fig:PKM_fidelity_circuit}, the $\mathbf{x}$-dependent gates act first, and the $\mathbf{y}$-dependent adjoint gates then act in reverse order. The gate symbols are listed in Tab.~\ref{Notations}. For finite-shot measurements, each kernel value is estimated by the relative frequency of the return event. For $N$ encoded samples, let $K$ be their kernel Gram matrix and $\rho_a$ their projectors. By \eqref{photonic_kernel}, $K$ is the kernel Gram matrix under the Hilbert-Schmidt inner product; therefore, for every $\mathbf{c}\in\mathbb{C}^{N}$, $\mathbf{c}^{\dagger}K\mathbf{c}=\|\sum_a c_a\rho_a\|_{\mathrm{F}}^2\geq0$, so the exact kernel Gram matrix is positive semidefinite. The return-event probability therefore supplies the scalar kernel value used by PKSAS for each query-key pair in the following section.

\begin{table}[!h]
\centering
\caption{Photonic gates used in the pairwise kernel circuit.}
\label{Notations}
\resizebox{\columnwidth}{!}{%
\begin{tabular*}{\columnwidth}{@{\extracolsep{\fill}}>{\raggedright\arraybackslash}p{0.2\columnwidth}>{\raggedright\arraybackslash}p{0.3\columnwidth}>{\centering\arraybackslash}p{0.38\columnwidth}@{}}
\hline
Photonic Gate & Mathematical Symbol & Graphical Symbol \\
\hline
PS & $PS_r(\varphi)$ &
{\resizebox{1.40cm}{!}{\begin{quantikz}[column sep=0.24cm]
\qw & \gate[style={fill=pkmtealfill,draw=none,minimum width=0.58cm,minimum height=0.42cm,text width=0.58cm,align=center,inner sep=1pt}]{PS} & \qw
\end{quantikz}}} \\
BS & $BS_r$ &
{\resizebox{1.40cm}{!}{\begin{quantikz}[row sep=0.12cm,column sep=0.24cm]
\qw & \gate[2,style={fill=pkmplumfill,draw=none,minimum width=0.58cm,minimum height=0.60cm,text width=0.58cm,align=center,inner sep=1pt}]{BS} & \qw \\
\qw & & \qw
\end{quantikz}}} \\
\hline
\end{tabular*}}
\end{table}

\section{Photonic Kernel Enhanced Transformer}\label{sec3}
This section presents the principle of PKSAM and describes the PKET architecture.

\subsection{Photonic Kernel Self-Attention Mechanism}

\begin{definition}[Photonic Kernel Self-Attention Score]\label{def:pksas}
For each head $h$, a shared trainable query/key projection $W_{\Phi}^{(h)}\in\mathbb{R}^{d_k\times d}$ maps token $X_i$ to query $q_i^{(h)}=W_{\Phi}^{(h)}X_i$ and key $k_i^{(h)}=W_{\Phi}^{(h)}X_i$. Let $\boldsymbol{\vartheta}_h$ denote the photonic parameters for head $h$, and let $\rho_i^{(h)}$ and $\rho_j^{(h)}$ be the projectors associated with the photonic encodings of query $q_i^{(h)}$ and key $k_j^{(h)}$, respectively.
The PKSAS between destination query $i$ and source key $j$ is their photonic Hilbert-Schmidt inner product:
\begingroup
\setlength{\abovedisplayskip}{3pt}
\setlength{\belowdisplayskip}{3pt}
\begin{equation}\label{PKSAS_score}
\kappa_{ij}^{(h)}=\langle\rho_i^{(h)},\rho_j^{(h)}\rangle_{\mathrm{HS}}=\operatorname{Tr}(\rho_i^{(h)}\rho_j^{(h)}).
\end{equation}
\endgroup
The scalar $\kappa_{ij}^{(h)}$ is the kernel value (equivalently, the return-event probability under \eqref{photonic_kernel}, with the query and key as its two inputs). Collecting all pairwise kernel values forms the kernel Gram matrix $G^{(h)}=[\kappa_{ij}^{(h)}]_{i,j=1}^{n}$. The corresponding projectors induce the squared Hilbert-Schmidt distance:
\begingroup
\setlength{\abovedisplayskip}{3pt}
\setlength{\belowdisplayskip}{3pt}
\begin{equation}\label{PKSAM_projector_geometry}
\|\rho_i^{(h)}-\rho_j^{(h)}\|_{\mathrm{F}}^2=2(1-\kappa_{ij}^{(h)}),
\end{equation}
\endgroup
The distance lies in $[0,\sqrt{2}]$ and vanishes exactly when the encoded states represent the same ray. This geometric comparison requires no separate trainable distance function.
\end{definition}

\begin{definition}[Photonic Kernel Self-Attention Mechanism]\label{def:pksam}
Given the kernel Gram matrix from Definition~\ref{def:pksas}, PKSAM row-normalizes each row to obtain attention weights. For each head $h$, let $r_i^{(h)}=\sum_{j=1}^{n}\kappa_{ij}^{(h)}$ be the row sum; then
\begingroup
\setlength{\abovedisplayskip}{3pt}
\setlength{\belowdisplayskip}{3pt}
\begin{equation}\label{PKSAS_normalization}
A_{ij}^{(h)}=\frac{\kappa_{ij}^{(h)}}{r_i^{(h)}},
\end{equation}
\endgroup
For each source token $j$, the value projection is $V_j^{(h)}=W_V^{(h)}X_j$, where $W_V^{(h)}\in\mathbb{R}^{d_v\times d}$. PKSAM applies the attention weights to these value vectors and sums over source tokens:
\begingroup
\setlength{\abovedisplayskip}{3pt}
\setlength{\belowdisplayskip}{3pt}
\begin{equation}\label{PKSAM}
o_i^{(h)}=\sum_{j=1}^{n}A_{ij}^{(h)}V_j^{(h)}.
\end{equation}
\endgroup
Thus, PKSAS defines the scalar query-key similarity, whereas PKSAM includes its row normalization and the weighted value aggregation.
\end{definition}

\begin{figure*}[!h]
\centering
\includegraphics[width=\textwidth]{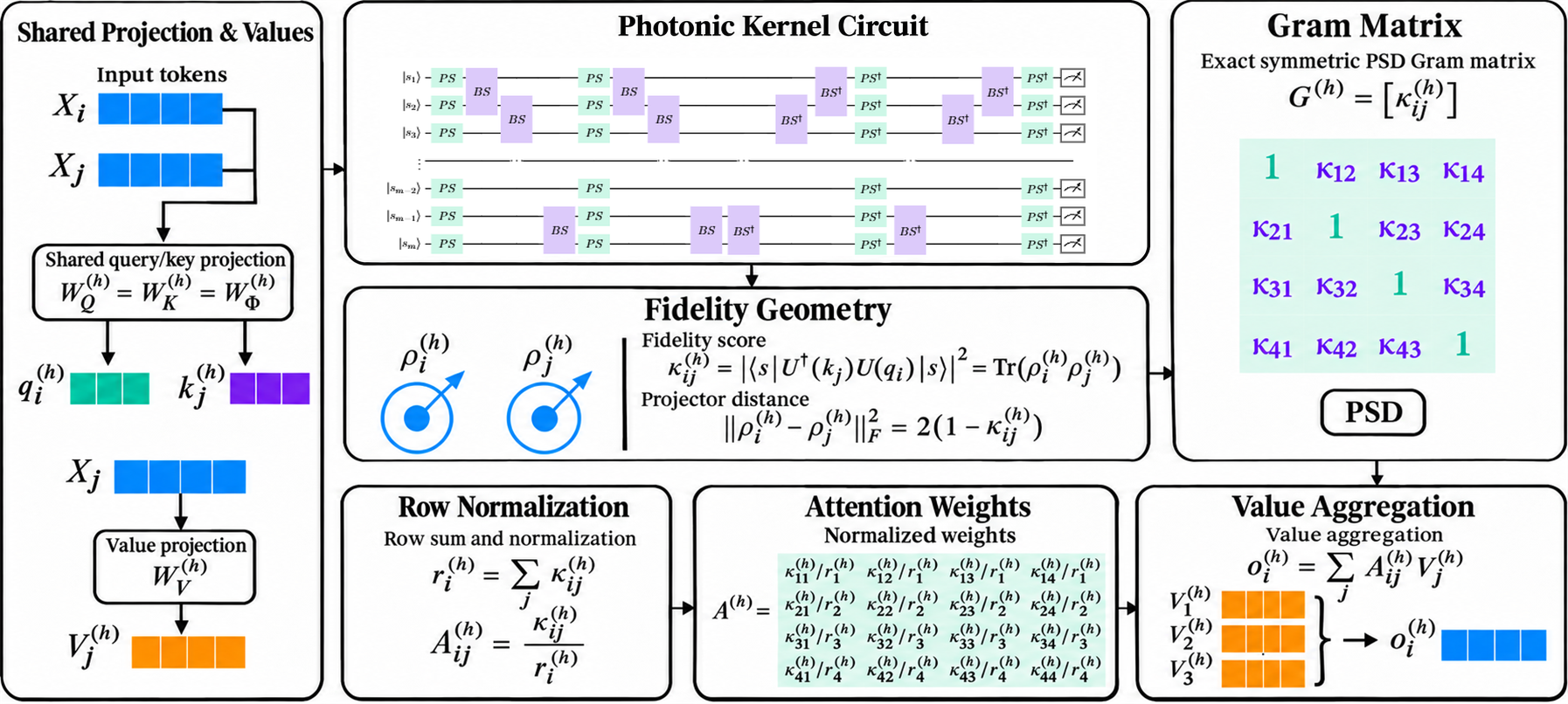}
\caption{Integrated PKSAM workflow. The shared projection maps input tokens to queries and keys, whose photonic feature states are compared by the fidelity kernel. Each return-event probability is a kernel value; together, these values form the kernel Gram matrix, which is row-normalized into attention weights for value aggregation.}
\label{fig:PKSAM_pairwise}
\end{figure*}

The query-key photonic circuit is illustrated in Fig.~\ref{fig:PKSAM_pairwise}.

\begin{theorem}[Kernel and normalization properties]\label{thm:pksam}
Assume exact fidelity-kernel probabilities and unmasked self-attention, so every token, including itself, is included in each row. For a fixed head $h$, define the kernel Gram matrix $G^{(h)}=[\kappa_{ij}^{(h)}]_{i,j=1}^{n}$ and attention weights $A^{(h)}=[A_{ij}^{(h)}]_{i,j=1}^{n}$. The kernel Gram matrix is symmetric positive semidefinite, with $G_{ii}^{(h)}=1$ and $0\leq\kappa_{ij}^{(h)}\leq1$. Its row sums satisfy $1\leq r_i^{(h)}\leq n$. Consequently, $A^{(h)}$ is nonnegative and row-stochastic, with $1/n\leq A_{ii}^{(h)}\leq1$ and $0\leq A_{ij}^{(h)}\leq1/2$ for $i\neq j$. If $D^{(h)}=\operatorname{diag}(r_1^{(h)},\ldots,r_n^{(h)})$, then $A^{(h)}$ is similar to the symmetric positive-semidefinite matrix $D^{(h)-1/2}G^{(h)}D^{(h)-1/2}$; hence all eigenvalues of $A^{(h)}$ are real and lie in $[0,1]$. In addition, $A^{(h)}$ is reversible with stationary distribution $\pi_i^{(h)}=r_i^{(h)}/\sum_{k=1}^{n}r_k^{(h)}$, which need not be unique if the matrix is reducible.
\end{theorem}
The guarantees above apply to exact kernel probabilities; independently sampled finite-shot estimates need not preserve symmetry or positive semidefiniteness.

\noindent\textit{Proof.} With the shared query/key projection, \eqref{photonic_kernel} gives $G^{(h)}$ as the kernel Gram matrix of the encoded tokens under the Hilbert-Schmidt inner product, hence it is positive semidefinite. The normalized states give unit diagonal, and the kernel values lie in $[0,1]$. If the feature map is non-injective, \eqref{PKSAM_projector_geometry} can assign zero separation to distinct tokens. The diagonal kernel value therefore gives $1\leq r_i^{(h)}\leq n$. By \eqref{PKSAS_normalization}, the attention weights $A^{(h)}$ are nonnegative with unit row sums; the diagonal bounds follow from $A_{ii}^{(h)}=1/r_i^{(h)}$, while for $i\neq j$, $A_{ij}^{(h)}\leq\kappa_{ij}^{(h)}/(1+\kappa_{ij}^{(h)})\leq1/2$. Finally,
$A^{(h)}=(D^{(h)})^{-1}G^{(h)}$, and its symmetric similar matrix is $(D^{(h)})^{1/2}A^{(h)}(D^{(h)})^{-1/2}=D^{(h)-1/2}G^{(h)}D^{(h)-1/2}$. Let $Z^{(h)}=\sum_{k=1}^{n}r_k^{(h)}$. Symmetry of $G^{(h)}$ gives the detailed-balance identity
$\pi_i^{(h)}A_{ij}^{(h)}=G_{ij}^{(h)}/Z^{(h)}=G_{ji}^{(h)}/Z^{(h)}=\pi_j^{(h)}A_{ji}^{(h)}$, so $\boldsymbol{\pi}^{(h)}$ is stationary.
The right-hand side is positive semidefinite by congruence, so the eigenvalues of $A^{(h)}$ are real and nonnegative. Row-stochasticity gives $\|A^{(h)}\|_{\infty}=1$, and hence $|\lambda|\leq1$ for every eigenvalue, proving the stated interval.\hfill$\square$

\begin{corollary}[Bounded value aggregation]\label{cor:pksam}
By \eqref{PKSAM}, for each head and destination token, the output lies in the convex hull of $\{V_j^{(h)}:1\leq j\leq n\}$ and satisfies $\|o_i^{(h)}\|_2\leq\max_{1\leq j\leq n}\|V_j^{(h)}\|_2$.
\end{corollary}
\noindent\textit{Proof.} Theorem~\ref{thm:pksam} gives nonnegative attention weights whose sum is one. Hence the head output is a convex combination of the value vectors, and the norm bound follows from the triangle inequality.\hfill$\square$

The exact-probability guarantees above distinguish the kernel geometry from finite-shot estimation. Suppose that each unordered pair $i<j$ is measured with $N$ independent circuit shots, that $\widehat{\kappa}_{ij}^{(h)}$ is the empirical frequency of the return event, that $\widehat{\kappa}_{ji}^{(h)}=\widehat{\kappa}_{ij}^{(h)}$, and that $\widehat{\kappa}_{ii}^{(h)}=1$. The symmetrized estimate is bounded entrywise and retains the unit diagonal.

\begin{theorem}[Finite-shot error bounds]\label{thm:pksam_shots}
For a fixed head $h$, define the pairwise estimation error by $\Delta_{ij}^{(h)}:=\widehat{\kappa}_{ij}^{(h)}-\kappa_{ij}^{(h)}$. For $n\geq2$ and any $\epsilon>0$, the empirical kernel values satisfy $\Pr\!(\exists\,i<j:\ |\Delta_{ij}^{(h)}|\geq\epsilon)\leq n(n-1)\exp(-2N\epsilon^2)$.
On the event that all pairwise errors are at most $\epsilon$, define $\widehat{r}_i^{(h)}=\sum_j\widehat{\kappa}_{ij}^{(h)}$ and $\widehat{A}_{ij}^{(h)}=\widehat{\kappa}_{ij}^{(h)}/\widehat{r}_i^{(h)}$. Then $\max_{i,j}|\widehat{A}_{ij}^{(h)}-A_{ij}^{(h)}|\leq\min\{n\epsilon,1\}$.
\end{theorem}
\noindent\textit{Proof.} Each off-diagonal estimate is the mean of $N$ independent Bernoulli variables with mean $\kappa_{ij}^{(h)}$. The concentration inequality in \cite{35} bounds the error probability for one unordered pair by $2\exp(-2N\epsilon^2)$. There are $n(n-1)/2$ such pairs, so the union bound gives the stated concentration bound. On the stated event, the exact and estimated row sums are both at least one because their diagonal entries equal one, and $|\widehat{r}_i^{(h)}-r_i^{(h)}|\leq(n-1)\epsilon$. For any $i,j$, using $0\leq\widehat{\kappa}_{ij}^{(h)}\leq1$ and $r_i^{(h)},\widehat{r}_i^{(h)}\geq1$ gives $|\widehat{A}_{ij}^{(h)}-A_{ij}^{(h)}|\leq|\widehat{\kappa}_{ij}^{(h)}-\kappa_{ij}^{(h)}|/r_i^{(h)}+\widehat{\kappa}_{ij}^{(h)}|r_i^{(h)}-\widehat{r}_i^{(h)}|/(r_i^{(h)}\widehat{r}_i^{(h)})$. Since $|\widehat{r}_i^{(h)}-r_i^{(h)}|\leq(n-1)\epsilon$, this is at most $\epsilon+(n-1)\epsilon=n\epsilon$. Both attention-weight matrices are row-stochastic, so their entries differ by at most one; combined with this estimate, this gives the stated attention-error bound.\hfill$\square$

Regardless of positive semidefiniteness, the symmetrized empirical kernel Gram matrix remains nonnegative with a unit diagonal, so its row-normalized attention weights are row-stochastic and the convex-hull bound in Corollary~\ref{cor:pksam} continues to hold for the estimated attention weights.
For PKET, each softmax-weighted head product in \eqref{transformer_multihead} is replaced by \eqref{PKSAM}.

\subsection{Photonic Kernel Enhanced Transformer}

\begin{figure}[!h]
\centering
\includegraphics[width=0.5\columnwidth]{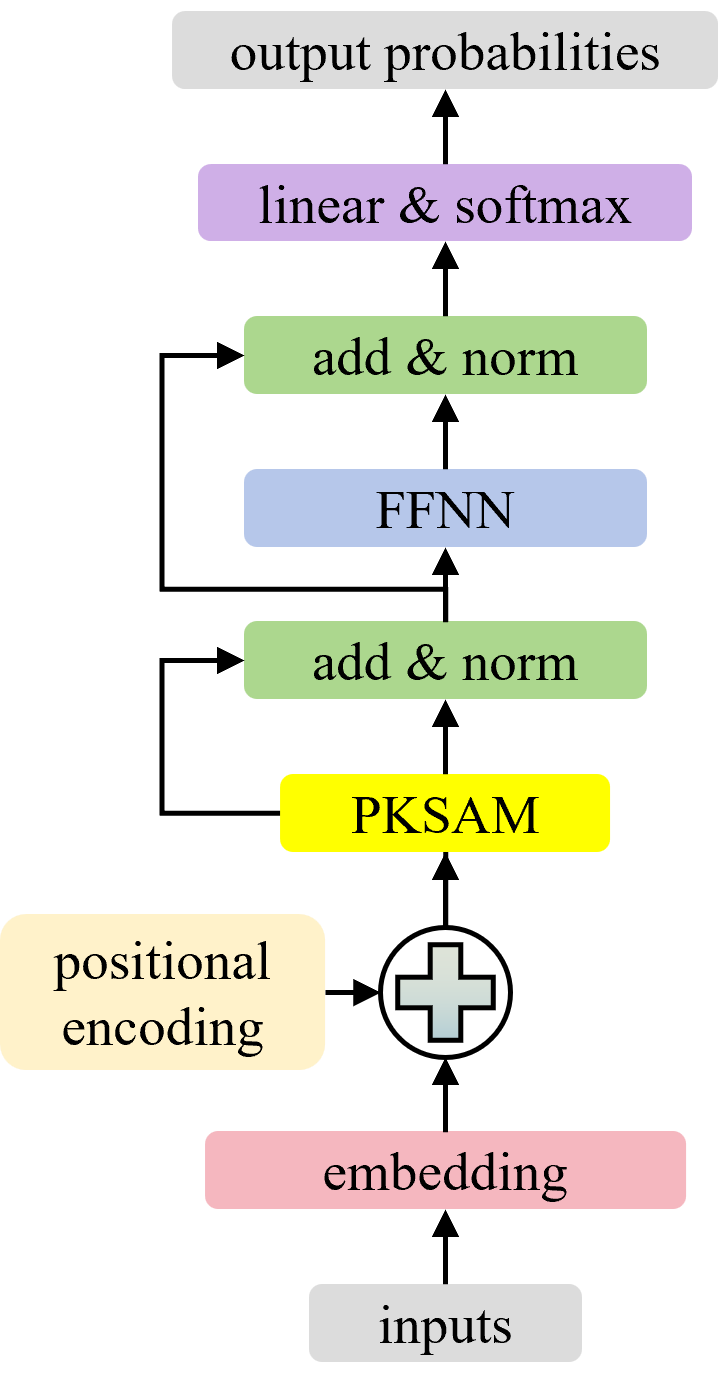}
\caption{Transformer encoder architecture of PKET for rotating-machinery fault classification.}
\label{fig:PKET_framework}
\end{figure}

PKET adopts the Transformer encoder and replaces its self-attention sublayer with PKSAM, as shown in Fig. \ref{fig:PKET_framework}.

First, let the model input consist of $m$ features. The embedding layer maps each feature to a $d$-dimensional representation and prepends a trainable class token $x_{\mathrm{cls}}$ to the sequence, yielding the embedding sequence $\mathbf{raw\_X}=(x_{\mathrm{cls}},x_1,\ldots,x_m)$, where $n=m+1$.
Next, let $\mathbf{p}=(p_1,\ldots,p_n)$ denote the positional encoding sequence. Applying \eqref{input} to the embeddings in $\mathbf{raw\_X}$ and the positions in $\mathbf{p}$ yields the model input sequence, with $X_1$ corresponding to the class token.

The resulting sequence is processed by PKSAM with $H$ heads and equal head and value widths, $d_h=d_v=d/H$. Each head uses the shared query/key projection defined in Definition~\ref{def:pksas} and the value projection defined in Definition~\ref{def:pksam}; its photonic parameters are independent across heads and shared across token pairs within each head. The kernel values are computed using \eqref{photonic_kernel}, and collecting them gives the kernel Gram matrix. Equation \eqref{PKSAS_normalization} produces the attention weights, and \eqref{PKSAM} aggregates the value vectors into the head output. The head outputs are concatenated and projected as in \eqref{transformer_multihead}. The resulting sequence is denoted by $o_1=(o_{1,1},\ldots,o_{1,n})$. The first add \& norm module in Fig. \ref{fig:PKET_framework} adds $o_1$ to $\mathbf{In}$ and applies layer normalization, producing $o_2=(o_{2,1},\ldots,o_{2,n})$.

Next, the position-wise FFN described above independently processes each $o_{2,i}$, producing $o_3=(o_{3,1},\ldots,o_{3,n})$. The second add \& norm module adds $o_3$ to $o_2$ and applies layer normalization, producing $o_4$.

Finally, the first vector in $o_4$, corresponding to the class token, is extracted and denoted by $h_{\mathrm{cls}}$. The linear \& softmax module in Fig. \ref{fig:PKET_framework} maps $h_{\mathrm{cls}}$ to the $C$-dimensional class space through a linear transformation and then applies softmax to obtain the output probabilities $\widehat{\mathbf{p}}=\operatorname{softmax}(W_c h_{\mathrm{cls}}+b_c)$.
Here, $W_c\in\mathbb{R}^{C\times d}$ and $b_c\in\mathbb{R}^{C}$ are the weight matrix and bias of the linear classifier, respectively. The $c$th component $\widehat{p}_c$ of $\widehat{\mathbf{p}}$ represents the predicted probability that the input belongs to class $c$. The final predicted class is $\widehat{y}=\arg\max_c\widehat{p}_c$.

\begingroup
\section{Experiments}\label{sec4}
PKET is evaluated on PyTorch, MerLin, and DeepQuantum \cite{36} for rotating machinery fault diagnosis using CWRU, JNU, MFPT, SEU, and UConn. The evaluation comprises five experiments.
\begin{itemize}
 \item \textbf{Experiment 1}. PKET is evaluated in a parameter-matched comparison with three classical Transformers and three quantum Transformers under the same data partition and training settings.
 \item \textbf{Experiment 2}. The held-out operating-condition evaluation reserves one complete operating condition for testing.
 \item \textbf{Experiment 3}. Noise robustness is evaluated under additive signal noise and photonic phase perturbation during inference.
 \item \textbf{Experiment 4}. Performance is evaluated at five proportions of labeled training groups.
 \item \textbf{Experiment 5}. The photonic fidelity term, PKSAS component, and precision setting are evaluated by controlled ablation.
\end{itemize}

\subsection{Datasets and Experimental Settings}
\subsubsection{Datasets}
CWRU contains 2,862 windows from four bearing conditions and four loads. JNU contains 4,800 windows from four bearing conditions and three speeds. MFPT contains 3,202 windows from three bearing conditions and seven operating conditions. SEU contains 4,000 windows from five drivetrain conditions and two speed-load settings. UConn contains 936 samples from nine gear conditions.
Each signal is divided into nonoverlapping 1,024-point windows and standardized by the mean and standard deviation of each window. The windows are divided by temporal groups into training, validation, and test sets with approximate proportions of 60\%, 20\%, and 20\%. All classical and quantum models use the same five random seeds, 11, 23, 47, 71, and 101. Experiment 2 reserves CWRU load 3, JNU 800 r/min, MFPT condition 7, and SEU condition 30 Hz-2 V for testing. UConn is not used in Experiment 2 because it has one published operating condition.

\subsubsection{Experimental Settings}
The shared training settings are listed in Tab. \ref{tab2}. All models use the same windows, data partitions, random seeds, batch size, fixed 50-epoch budget, optimizer, learning rate schedule, and evaluation metrics. Early stopping is not used, and the parameters obtained at epoch 50 are used for testing. The primary metric is macro-F1. Accuracy, balanced accuracy, macro-AUROC, parameter count, training time, and GPU simulation time are also recorded. Every mean and sample standard deviation is calculated from the five random seeds.
The parameter-matched model settings are listed in Tab. \ref{tabmodel}. All models use a 32-dimensional embedding, a one-layer Transformer encoder, four heads, and the same normalization and classifier. The FFN dimensions are adjusted to keep the trainable parameter difference within 100. The maximum difference is 38 parameters. PKET uses five photonic modes and the input state $[1,0,1,0,1]$. The three quantum Transformers use four qubits.

\begin{table}[!h]
\centering
\caption{Experimental settings.}
\label{tab2}
\setlength{\tabcolsep}{5pt}
\renewcommand{\arraystretch}{1.12}
\resizebox{\columnwidth}{!}{%
\begin{tabular}{@{}>{\raggedright\arraybackslash}p{0.27\columnwidth}>{\raggedright\arraybackslash}p{0.65\columnwidth}@{}}
\hline
Item & Setting \\
\hline
Datasets & CWRU, JNU, MFPT, SEU, and UConn \\
Input Length and Patch Length & 1,024 and 128 \\
Training, Validation, and Test Partition & Approximately 60\%, 20\%, and 20\% by temporal group \\
Random Seeds & 11, 23, 47, 71, and 101 for every model \\
Training Epochs & 50 for every model \\
Batch Size & 16 \\
Learning Rate & $5.00\times10^{-4}$ with cosine decay \\
Optimizer and Weight Decay & AdamW and $1.00\times10^{-3}$ \\
Embedding Dimension & 32 \\
Transformer Depth and Heads & 1 and 4 \\
Gradient Clip Norm & 0.50 \\
Photonic Modes and Input State & Five and $[1,0,1,0,1]$ \\
Quantum Wires & Four \\
Execution Device & NVIDIA L4 GPU with float32 \\
\hline
\end{tabular}}
\end{table}

\begin{table*}[!h]
\centering
\caption{Parameter-matched model configurations for Experiment 1.}
\label{tabmodel}
\resizebox{\textwidth}{!}{%
\begin{tabular}{llccc}
\hline
Model & Attention Mapping & FFN Dimension & Four-Class Parameters & Parameter Difference \\
\hline
Softmax Transformer & Scaled dot-product mapping & 50 & 12,214 & $-26$ \\
Linear Transformer & Positive linear mapping & 50 & 12,214 & $-26$ \\
TST-1D & Class-token softmax mapping & 50 & 12,278 & $+38$ \\
HQViT-1D & Quantum token mapping & 46 & 12,258 & $+18$ \\
Quixer-1D & Quantum polynomial mapping & 46 & 12,261 & $+21$ \\
QSAM-1D & Quantum query-key-value mapping & 90 & 12,270 & $+30$ \\
PKET & PKSAM mapping & 64 & 12,240 & 0 \\
\hline
\end{tabular}}
\end{table*}

\subsection{Experiment 1: Parameter-Matched Transformer Comparison}
In this parameter-matched comparison, PKET is compared with the six Transformer models in Tab. \ref{tabmodel} under the same input, data partition, random seeds, optimizer, and fixed 50-epoch training budget. Tab. \ref{tab3} reports the exact macro-F1 results, and Fig. \ref{fig3_history} shows the validation-accuracy histories. (1) \textbf{Average performance}. PKET obtains the highest macro-F1 of $0.9284\pm0.0689$, compared with $0.8998\pm0.0851$ for QSAM-1D and $0.8984\pm0.0878$ for the Softmax Transformer. (2) \textbf{Dataset-level performance}. PKET obtains the highest macro-F1 on CWRU, JNU, MFPT, and SEU and ties for the highest result on UConn. Its dataset-level means are 1.0000, 0.8343, 0.9171, 0.8907, and 1.0000, respectively. (3) \textbf{Training behavior}. The validation-accuracy histories stabilize within the common 50-epoch budget. At epoch 50, the mean validation accuracies of PKET on CWRU, JNU, MFPT, SEU, and UConn are 1.0000, 0.8115, 0.9078, 0.8738, and 1.0000, giving the highest or tied-highest result on each dataset. (4) \textbf{Statistical result}. Paired Wilcoxon tests with Holm correction give adjusted $p$ values below $1.38\times10^{-4}$ for all six comparisons.

\begin{figure}[!h]
\centering
\includegraphics[width=\columnwidth]{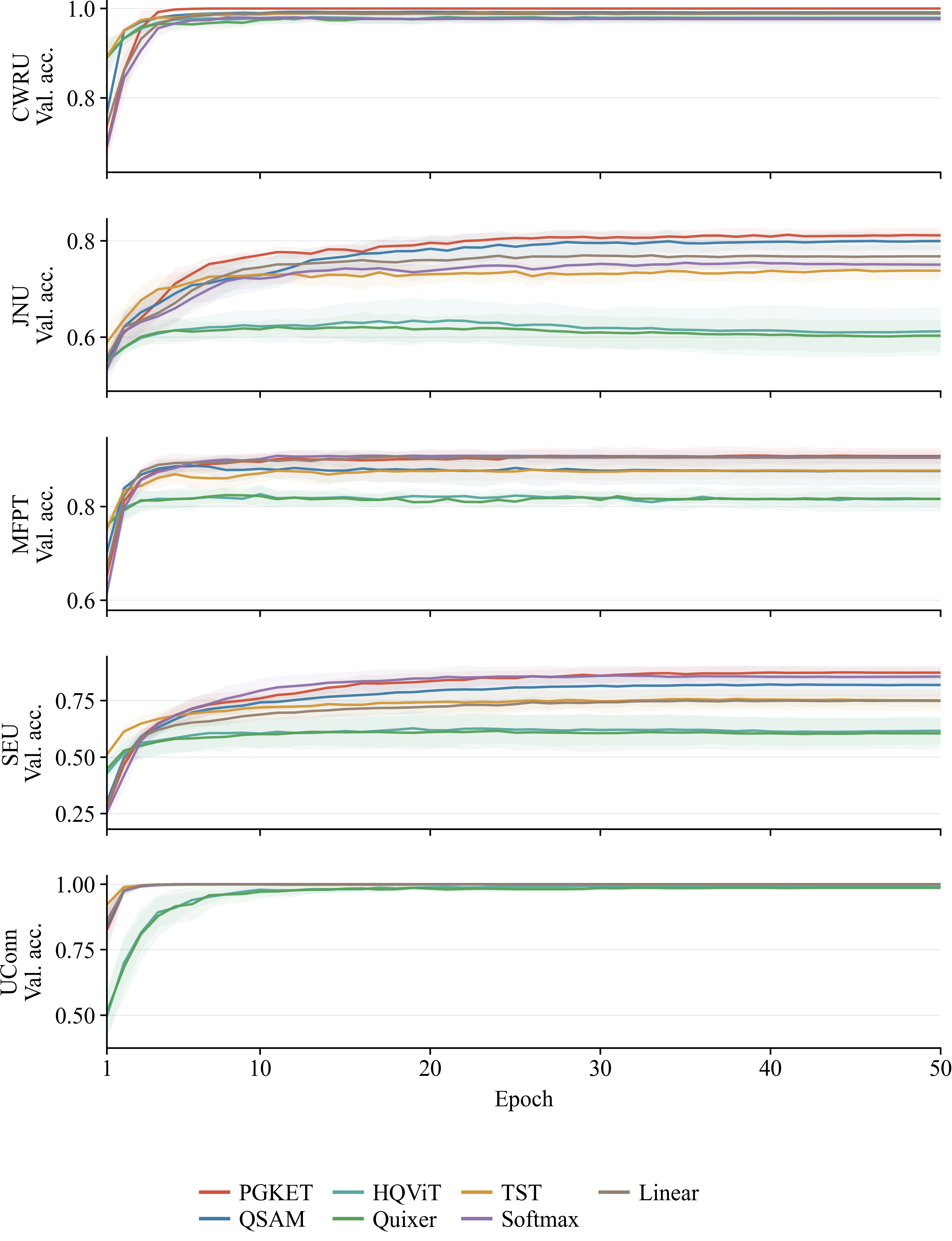}
\caption{Validation-accuracy histories over 50 epochs. Lines and shaded regions denote the mean and standard deviation across five random seeds.}
\label{fig3_history}
\end{figure}

\begin{table*}[!h]
\centering
\caption{Macro-F1 in Experiment 1, mean $\pm$ standard deviation.}
\label{tab3}
\setlength{\tabcolsep}{3pt}
\begin{tabular}{lcccccc}
\hline
Model & CWRU & JNU & MFPT & SEU & UConn & Overall \\
\hline
Softmax Transformer & $0.9699\pm0.0111$ & $0.7702\pm0.0140$ & $0.9070\pm0.0306$ & $0.8472\pm0.0477$ & $0.9979\pm0.0047$ & $0.8984\pm0.0878$ \\
Linear Transformer & $0.9823\pm0.0049$ & $0.7866\pm0.0185$ & $0.9078\pm0.0369$ & $0.7761\pm0.0465$ & $0.9989\pm0.0024$ & $0.8903\pm0.0995$ \\
TST-1D & $0.9839\pm0.0091$ & $0.7563\pm0.0248$ & $0.8869\pm0.0232$ & $0.7699\pm0.0441$ & $\mathbf{1.0000\pm0.0000}$ & $0.8794\pm0.1073$ \\
HQViT-1D & $0.9749\pm0.0093$ & $0.6074\pm0.0186$ & $0.8290\pm0.0271$ & $0.6567\pm0.0644$ & $0.9853\pm0.0163$ & $0.8106\pm0.1629$ \\
Quixer-1D & $0.9677\pm0.0155$ & $0.6205\pm0.0172$ & $0.8204\pm0.0295$ & $0.6314\pm0.0655$ & $0.9820\pm0.0148$ & $0.8044\pm0.1626$ \\
QSAM-1D & $0.9824\pm0.0092$ & $0.8003\pm0.0188$ & $0.8788\pm0.0422$ & $0.8375\pm0.0487$ & $\mathbf{1.0000\pm0.0000}$ & $0.8998\pm0.0851$ \\
PKET & $\mathbf{1.0000\pm0.0000}$ & $\mathbf{0.8343\pm0.0210}$ & $\mathbf{0.9171\pm0.0404}$ & $\mathbf{0.8907\pm0.0242}$ & $\mathbf{1.0000\pm0.0000}$ & $\mathbf{0.9284\pm0.0689}$ \\
\hline
\end{tabular}
\end{table*}

\subsection{Experiment 2: Held-Out Operating-Condition Evaluation}
In this held-out operating-condition evaluation, one operating condition from CWRU, JNU, MFPT, and SEU is reserved exclusively for testing, and all comparison models use the same source-condition training samples and held-out target-condition test samples. Tab. \ref{tab4} reports the exact results. (1) \textbf{Dataset-level performance}. PKET obtains the highest macro-F1 on CWRU and JNU, with $0.9992\pm0.0019$ and $0.8414\pm0.0150$, respectively, and obtains 0.3600 and 0.2760 on MFPT and SEU. (2) \textbf{Average performance}. PKET obtains $0.6191\pm0.3198$, exceeding five of the six comparison models, while QSAM-1D obtains $0.6433\pm0.2728$. (3) \textbf{Relative advantage}. Averaged across the four datasets, the differences between PKET and HQViT-1D, Quixer-1D, Linear Transformer, Softmax Transformer, and TST-1D are $+6.97$, $+6.89$, $+4.09$, $+3.86$, and $+2.59$ percentage points, respectively, while the difference relative to QSAM-1D is $-2.41$ percentage points. (4) \textbf{Cross-dataset variation}. The standard deviations of these relative gains across datasets range from 4.48 to 12.44 percentage points, indicating that the magnitude of the relative gain depends on the held-out operating condition.

\begin{table*}[!h]
\centering
\caption{Macro-F1 in the held-out operating-condition evaluation, mean $\pm$ standard deviation.}
\label{tab4}
\setlength{\tabcolsep}{3pt}
\begin{tabular}{lccccc}
\hline
Model & CWRU & JNU & MFPT & SEU & Overall \\
\hline
Softmax Transformer & $0.9673\pm0.0197$ & $0.7780\pm0.0092$ & $0.3902\pm0.0318$ & $0.1867\pm0.0621$ & $0.5806\pm0.3180$ \\
Linear Transformer & $0.9854\pm0.0098$ & $0.8034\pm0.0187$ & $\mathbf{0.4060\pm0.0134}$ & $0.1179\pm0.0389$ & $0.5782\pm0.3478$ \\
TST-1D & $0.9709\pm0.0107$ & $0.7717\pm0.0208$ & $0.3962\pm0.0410$ & $0.2343\pm0.0616$ & $0.5933\pm0.3022$ \\
HQViT-1D & $0.9475\pm0.0307$ & $0.5925\pm0.0443$ & $0.3933\pm0.0807$ & $0.2646\pm0.0995$ & $0.5495\pm0.2720$ \\
Quixer-1D & $0.9636\pm0.0173$ & $0.6068\pm0.0304$ & $0.3773\pm0.0798$ & $0.2531\pm0.1093$ & $0.5502\pm0.2847$ \\
QSAM-1D & $0.9807\pm0.0090$ & $0.8127\pm0.0138$ & $0.3581\pm0.0499$ & $\mathbf{0.4215\pm0.0965}$ & $\mathbf{0.6433\pm0.2728}$ \\
PKET & $\mathbf{0.9992\pm0.0019}$ & $\mathbf{0.8414\pm0.0150}$ & $0.3600\pm0.0691$ & $0.2760\pm0.0858$ & $0.6191\pm0.3198$ \\
\hline
\end{tabular}
\end{table*}

\subsection{Experiment 3: Noise-Robustness Evaluation}
For the noise-robustness evaluation, the models trained in Experiment 1 are evaluated without retraining under additive signal noise at Signal-to-Noise Ratios (SNRs) of 20 dB, 10 dB, 0 dB, and $-5$ dB. PKET is additionally evaluated under photonic phase perturbation at phase-perturbation levels of 0.00, 0.02, 0.05, and 0.10. Tab. \ref{tab5} reports the exact additive-noise results, and Fig. \ref{fig5_phase} shows the phase-perturbation results. (1) \textbf{Moderate-SNR performance}. PKET obtains the highest macro-F1 at SNRs of 20 dB and 10 dB, with $0.9197\pm0.0802$ and $0.8558\pm0.1651$, respectively. (2) \textbf{Low-SNR performance}. At SNRs of 0 dB and $-5$ dB, PKET retains macro-F1 values of $0.5264\pm0.2729$ and $0.3563\pm0.2287$, with greater cross-dataset dispersion than at the two higher SNRs. (3) \textbf{Photonic phase perturbation}. CWRU and UConn remain at 1.0000 across all four phase-perturbation levels. From level 0.00 to 0.10, the macro-F1 values change from 0.8343 to 0.8327 on JNU, from 0.9171 to 0.9137 on MFPT, and from 0.8907 to 0.8883 on SEU. The largest dataset-level decrease across the tested phase-perturbation levels is 0.0033.

\begin{figure}[!h]
\centering
\includegraphics[width=\columnwidth]{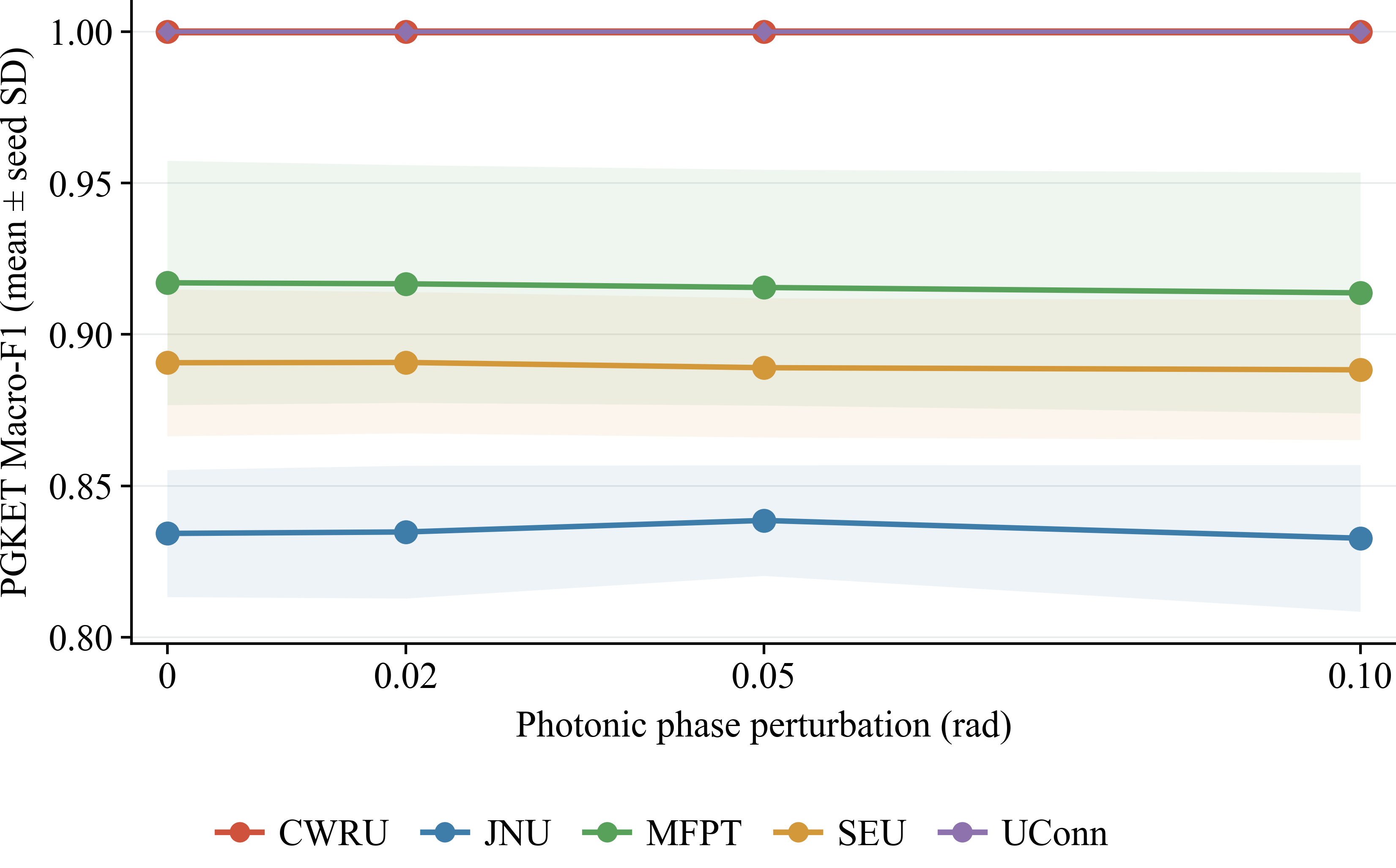}
\caption{Dataset-level PKET macro-F1 under photonic phase perturbation at different phase-perturbation levels. Lines and shaded regions denote the mean and standard deviation across five random seeds.}
\label{fig5_phase}
\end{figure}

\begin{table*}[!h]
\centering
\caption{Macro-F1 under additive signal noise at different SNRs, mean $\pm$ standard deviation.}
\label{tab5}
\begin{tabular}{lcccc}
\hline
Model & SNR of 20 dB & SNR of 10 dB & SNR of 0 dB & SNR of $-5$ dB \\
\hline
Softmax Transformer & $0.8934\pm0.0930$ & $0.8370\pm0.1595$ & $0.5513\pm0.2666$ & $0.3631\pm0.2344$ \\
Linear Transformer & $0.8838\pm0.1062$ & $0.8243\pm0.1746$ & $0.5438\pm0.2561$ & $0.3594\pm0.2318$ \\
TST-1D & $0.8703\pm0.1142$ & $0.8073\pm0.1800$ & $\mathbf{0.6058\pm0.2453}$ & $\mathbf{0.4352\pm0.2039}$ \\
HQViT-1D & $0.8053\pm0.1643$ & $0.7399\pm0.1922$ & $0.2623\pm0.0944$ & $0.1475\pm0.0487$ \\
Quixer-1D & $0.8006\pm0.1635$ & $0.7289\pm0.1881$ & $0.2489\pm0.0817$ & $0.1443\pm0.0445$ \\
QSAM-1D & $0.8953\pm0.0893$ & $0.8340\pm0.1614$ & $0.5423\pm0.2364$ & $0.3610\pm0.2346$ \\
PKET & $\mathbf{0.9197\pm0.0802}$ & $\mathbf{0.8558\pm0.1651}$ & $0.5264\pm0.2729$ & $0.3563\pm0.2287$ \\
\hline
\end{tabular}
\end{table*}

\subsection{Experiment 4: Proportion of Labeled Training Groups}
In this experiment, the proportion of labeled training groups is set to 5\%, 10\%, 25\%, 50\%, or 100\%, while the validation and test sets remain fixed. Tab. \ref{tab6} reports the exact results across proportions, and Fig. \ref{fig6_gain} compares the gains from 5\% to 100\%. (1) \textbf{Label efficiency}. PKET obtains macro-F1 values of 0.6257, 0.6783, 0.8091, 0.8804, and 0.9284 as this proportion increases, and gives the highest result from 10\% to 100\%. (2) \textbf{Performance at 5\%}. At a 5\% proportion of labeled training groups, PKET obtains $0.6257\pm0.2015$; its mean across all five proportions is 0.7844, compared with 0.7597 for the strongest comparison model across the same proportions. (3) \textbf{Performance gain}. As the proportion of labeled training groups increases from 5\% to 100\%, the macro-F1 gain for PKET is 30.27 percentage points. The corresponding gains are 32.38 for QSAM-1D, 30.41 for the Softmax Transformer, 28.56 for the Linear Transformer, 25.52 for HQViT-1D, 25.23 for Quixer-1D, and 23.28 for TST-1D. These gains show substantial variation across datasets, as indicated by the standard-deviation error bars. (4) \textbf{Stability}. The standard deviation of PKET decreases from 0.2015 at a 5\% proportion to 0.0689 at a 100\% proportion.

\begin{figure}[!h]
\centering
\includegraphics[width=\columnwidth]{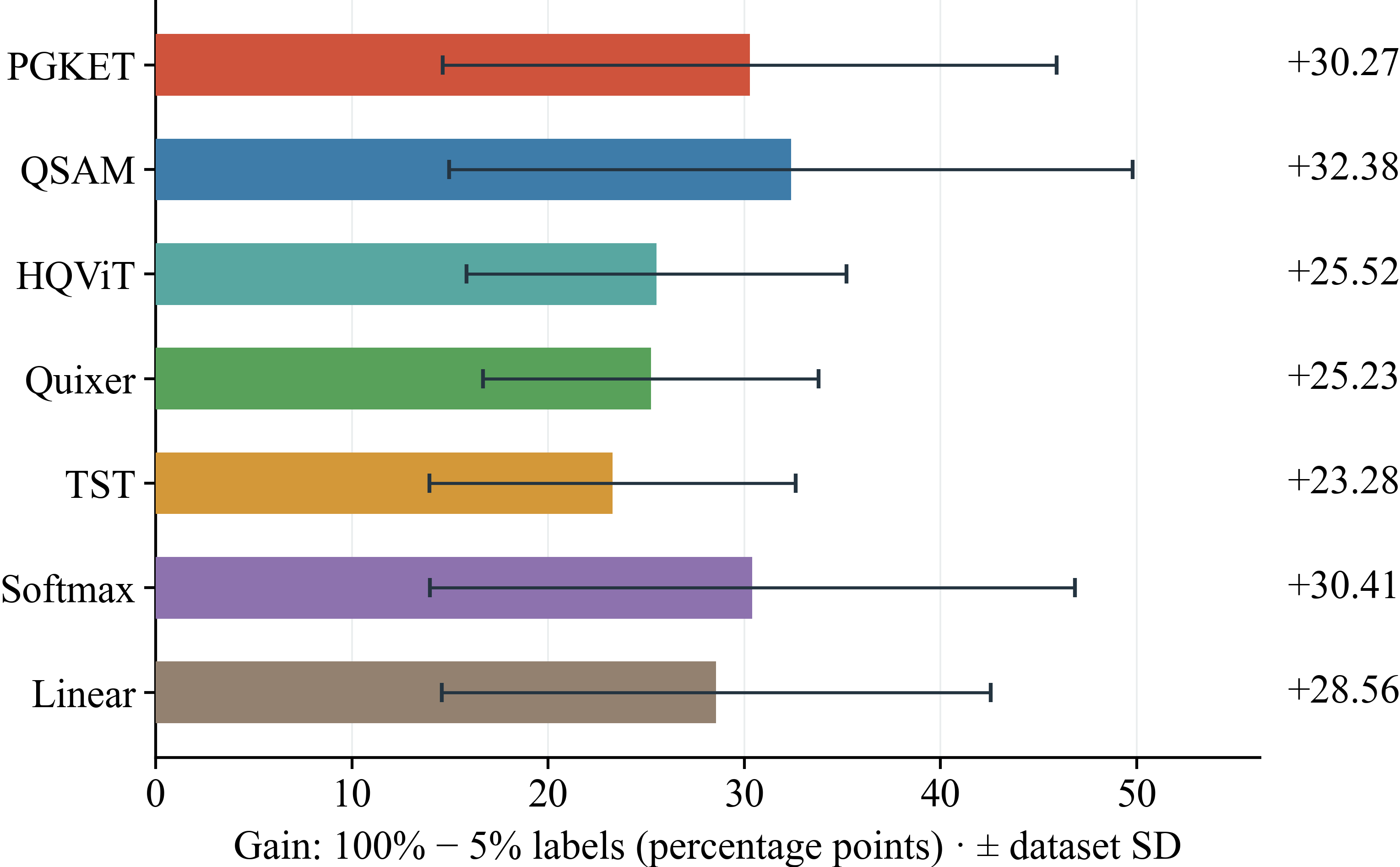}
\caption{Macro-F1 gain as the proportion of labeled training groups increases from 5\% to 100\%, averaged across five datasets. Error bars denote the standard deviation across datasets.}
\label{fig6_gain}
\end{figure}

\begin{table*}[!h]
\centering
\caption{Macro-F1 at different proportions of labeled training groups.}
\label{tab6}
\resizebox{\textwidth}{!}{%
\begin{tabular}{lccccc}
\hline
Model & 5\% & 10\% & 25\% & 50\% & 100\% \\
\hline
Softmax Transformer & $0.5943\pm0.2157$ & $0.6224\pm0.2257$ & $0.7503\pm0.1734$ & $0.8344\pm0.1316$ & $0.8984\pm0.0878$ \\
Linear Transformer & $0.6047\pm0.2058$ & $0.6426\pm0.2187$ & $0.7590\pm0.1732$ & $0.8297\pm0.1415$ & $0.8903\pm0.0995$ \\
TST-1D & $\mathbf{0.6466\pm0.1829}$ & $0.6753\pm0.2014$ & $0.7733\pm0.1689$ & $0.8240\pm0.1435$ & $0.8794\pm0.1073$ \\
HQViT-1D & $0.5554\pm0.1714$ & $0.6067\pm0.2060$ & $0.6864\pm0.2001$ & $0.7555\pm0.1930$ & $0.8106\pm0.1629$ \\
Quixer-1D & $0.5521\pm0.1678$ & $0.5979\pm0.2008$ & $0.6868\pm0.1978$ & $0.7544\pm0.1899$ & $0.8044\pm0.1626$ \\
QSAM-1D & $0.5760\pm0.2361$ & $0.6211\pm0.2616$ & $0.7145\pm0.2055$ & $0.7998\pm0.1588$ & $0.8998\pm0.0851$ \\
PKET & $0.6257\pm0.2015$ & $\mathbf{0.6783\pm0.2352}$ & $\mathbf{0.8091\pm0.1649}$ & $\mathbf{0.8804\pm0.1101}$ & $\mathbf{0.9284\pm0.0689}$ \\
\hline
\end{tabular}}
\end{table*}

\subsection{Experiment 5: Ablation and Graphics Processing Unit Simulation Time Test}
In this experiment, the complete PKET is compared with four variants that use isotropic precision, remove the PKSAS component, remove the photonic fidelity term, or replace PKSAM with softmax attention. All variants use the same data partition, random seeds, and fixed 50-epoch training budget. Fig. \ref{fig7} and Tab. \ref{tab7} show the following results. (1) \textbf{Dataset-level ablation}. PKET obtains macro-F1 values of 1.0000, 0.8343, 0.9171, 0.8907, and 1.0000 on CWRU, JNU, MFPT, SEU, and UConn. Isotropic precision closely matches PKET, while removing PKSAS or the photonic fidelity term reduces performance on JNU, MFPT, and SEU but not on CWRU or UConn. Replacing PKSAM with softmax attention gives lower means on all five datasets, with decreases of 3.01, 6.41, 1.01, 4.35, and 0.21 percentage points, respectively. (2) \textbf{Component contribution}. The overall macro-F1 of PKET is $0.9284\pm0.0689$, compared with $0.9238\pm0.0728$ without the PKSAS component, $0.9214\pm0.0761$ without the photonic fidelity term, and $0.8984\pm0.0878$ with softmax replacement. Isotropic precision gives $0.9291\pm0.0679$. (3) \textbf{Statistical result}. The Holm-adjusted $p$ values reported in Tab. \ref{tab7} are 0.0309 without the PKSAS component, 0.0081 without the photonic fidelity term, and $1.84\times10^{-4}$ with softmax replacement, whereas the value for isotropic precision is 0.7451. (4) \textbf{GPU simulation time}. PKET requires 6.9684 ms per sample, compared with 0.0772 ms per sample for softmax replacement.

\begin{figure}[!h]
\centering
\includegraphics[width=\columnwidth]{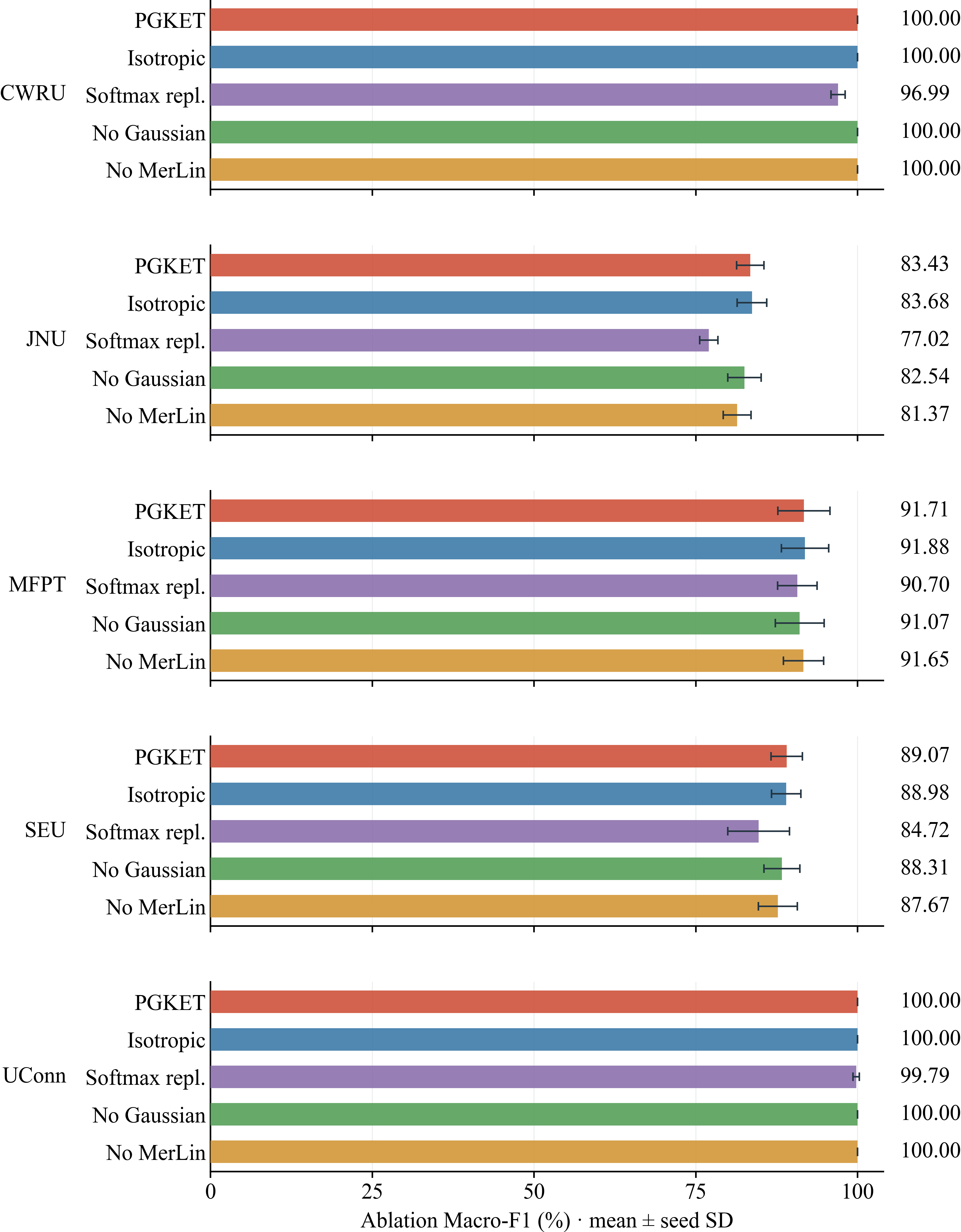}
\caption{Dataset-level ablation macro-F1, reported as the mean and standard deviation across five random seeds.}
\label{fig7}
\end{figure}

\begin{table*}[!h]
\centering
\caption{Ablation and GPU simulation time results.}
\label{tab7}
\setlength{\tabcolsep}{3pt}
\begin{tabular}{lccccc}
\hline
Metric & PKET & \shortstack{Isotropic\\precision} & \shortstack{Without PKSAS\\component} & \shortstack{Without photonic\\fidelity term} & \shortstack{Softmax\\replacement} \\
\hline
Macro-F1 & $0.9284\pm0.0689$ & $0.9291\pm0.0679$ & $0.9238\pm0.0728$ & $0.9214\pm0.0761$ & $0.8984\pm0.0878$ \\
Accuracy & 0.9297 & 0.9303 & 0.9253 & 0.9229 & 0.9018 \\
Mean parameter count & 12,273 & 12,273 & 12,273 & 12,273 & 12,247 \\
\shortstack[l]{GPU simulation time\\(ms per sample)} & 6.9684 & 6.9006 & 7.0291 & 0.1226 & 0.0772 \\
\shortstack[l]{Holm-adjusted $p$ value} & - & 0.7451 & 0.0309 & 0.0081 & $1.84\times10^{-4}$ \\
\hline
\end{tabular}
\end{table*}
\endgroup

\section{Conclusion}\label{sec5}
PKET integrates PKSAM into a Transformer encoder for rotating-machinery fault diagnosis under interference, noise, and changing operating conditions. Under exact kernel probabilities, its kernel Gram matrix is positive semidefinite, and its attention weights aggregate value vectors within their convex hull.
Five experiments on CWRU, JNU, MFPT, SEU, and UConn include a parameter-matched comparison and evaluate held-out operating conditions, noise robustness under additive signal noise and photonic phase perturbation, proportions of labeled training groups, and component ablations. PKET achieves the highest average macro-F1 of $0.9284\pm0.0689$ in the parameter-matched comparison, while QSAM-1D performs better in the held-out operating-condition evaluation, with $0.6433\pm0.2728$ compared with $0.6191\pm0.3198$ for PKET. PKET also achieves the highest macro-F1 under additive signal noise at SNRs of 20 dB and 10 dB and across proportions of labeled training groups from 10\% to 100\%; the largest dataset-level macro-F1 decrease across phase-perturbation levels under photonic phase perturbation is 0.0033. Replacing PKSAM with softmax attention lowers the mean macro-F1 on all five datasets.


\begin{thebibliography}{99}
\normalsize
\sloppy

\bibitem{1}
O. Matania et al., ``Signal Processing for the Condition-Based Maintenance of Rotating Machines via Vibration Analysis: A Tutorial,'' \textit{Sensors}, vol. 24, no. 2, Art. no. 454, 2024, doi: 10.3390/s24020454.

\bibitem{2}
Y. Wang et al., ``Vibration Characterization of Rolling Bearings with Compound Fault Features under Multiple Interference Factors,'' \textit{PLOS ONE}, vol. 19, no. 2, Art. no. e0297935, 2024, doi: 10.1371/journal.pone.0297935.

\bibitem{3}
N. Li et al., ``Multi-Scale CNN with Efficient Channel Attention-Based Feature Fusion for Robust Diagnosis of Rolling Bearing Incipient Fault Using Vibration and Acoustic Emission Signals,'' \textit{Measurement}, vol. 279, Art. no. 121710, 2026, doi: 10.1016/j.measurement.2026.121710.

\bibitem{4}
S. Kim et al., ``Multi-Scale Signal Transformer with Signal Processing-Based Attention Interpretation for Fault Diagnosis of Rotating Machinery under Variable Speed Conditions,'' \textit{Reliability Engineering \& System Safety}, vol. 271, Art. no. 112243, 2026, doi: 10.1016/j.ress.2026.112243.

\bibitem{5}
M. Rao et al., ``Normalizing Vibration Signals with a Novel Piecewise Power Fitting Method for Intelligent Fault Detection of Rotating Machinery,'' \textit{Mechanical Systems and Signal Processing}, vol. 221, Art. no. 111751, 2024, doi: 10.1016/j.ymssp.2024.111751.

\bibitem{6}
W. Wang et al., ``Sparse Time-Domain Synchronous Averaging with Adaptive Bandwidth for Rotating Machinery Fault Diagnosis under Speed Fluctuation Conditions,'' \textit{Mechanical Systems and Signal Processing}, vol. 251, Art. no. 114119, 2026, doi: 10.1016/j.ymssp.2026.114119.

\bibitem{7}
G. Wang et al., ``Fault Diagnosis of Rolling Bearing under Time-Varying Rotational Speeds via Improved S High-Order Synchroextracting Transform,'' \textit{ISA Transactions}, vol. 170, pp. 288-310, 2026, doi: 10.1016/j.isatra.2026.01.016.

\bibitem{8}
T. Gao et al., ``A Domain Feature Decoupling Network for Rotating Machinery Fault Diagnosis under Unseen Operating Conditions,'' \textit{Reliability Engineering \& System Safety}, vol. 252, Art. no. 110449, 2024, doi: 10.1016/j.ress.2024.110449.

\bibitem{9}
G. Zhang et al., ``Dual Disentanglement Domain Generalization Method for Rotating Machinery Fault Diagnosis,'' \textit{Mechanical Systems and Signal Processing}, vol. 228, Art. no. 112460, 2025, doi: 10.1016/j.ymssp.2025.112460.

\bibitem{10}
Z. Ren et al., ``Domain-Augmented Open-Set Generalization Framework for Fault Diagnosis in Rotating Machinery,'' \textit{Engineering Applications of Artificial Intelligence}, vol. 178, pt. 2, Art. no. 115134, 2026, doi: 10.1016/j.engappai.2026.115134.

\bibitem{11}
N. T. Du et al., ``Automatic Rolling Bearings Fault Classification: A Case Study at Varying Speed Conditions,'' \textit{Frontiers in Mechanical Engineering}, vol. 10, Art. no. 1341466, 2024, doi: 10.3389/fmech.2024.1341466.

\bibitem{12}
Z. Fang et al., ``Amplitude Normalization for Speed-Induced Modulation in Rotating Machinery Measurements,'' \textit{Sensors}, vol. 25, no. 20, Art. no. 6374, 2025, doi: 10.3390/s25206374.

\bibitem{13}
M. F. Siddique et al., ``A Physics-Guided Statistical Framework for Bearing Fault Diagnosis under Unit Variability and Rotational Speed Uncertainty,'' \textit{Machines}, vol. 14, no. 10, Art. no. 1140, 2026, doi: 10.3390/machines14101140.

\bibitem{14}
T. Yang et al., ``Target-Free Causal-Gated Domain Generalization for Rotating Machinery Fault Diagnosis under Operating-Condition Shifts in Smart Factories,'' \textit{Applied Soft Computing}, vol. 202, pt. B, Art. no. 115870, 2026, doi: 10.1016/j.asoc.2026.115870.

\bibitem{15}
S. Zhao et al., ``Multi-Level Confusion Augmentation and Joint Domain Generalization for Fault Diagnosis under Unseen Conditions,'' \textit{Measurement Science and Technology}, vol. 37, no. 6, Art. no. 066103, 2026, doi: 10.1088/1361-6501/ae4049.

\bibitem{16}
S. Lu et al., ``A Teager Energy Operator-Informed Shrinkage Residual Network for End-to-End Noise-Robust Fault Diagnosis of Rotating Machinery,'' \textit{ISA Transactions}, vol. 176, pp. 157-173, 2026, doi: 10.1016/j.isatra.2026.06.009.

\bibitem{17}
H. Zhao et al., ``Synergy-Driven Time-Frequency Adversarial Network for Characterizing Fault Characteristic Frequencies in Rotating Machinery,'' \textit{ISA Transactions}, 2026, doi: 10.1016/j.isatra.2026.09.028.

\bibitem{18}
B. L. Schumaker, ``Quantum Mechanical Pure States with Gaussian Wave Functions,'' \textit{Physics Reports}, vol. 135, no. 6, pp. 317-408, 1986.

\bibitem{19}
S. Ooka et al., ``Efficient Classification of Photonic Quantum States with Quantum Kernel Method,'' in \textit{CLEO: Fundamental Science}, 2026, paper FM3A.5, doi: 10.1364/CLEO\_FS.2026.FM3A.5.

\bibitem{20}
Z. Li et al., ``Machine Learning of Quantum Data Using Optimal Similarity Measurements,'' arXiv preprint arXiv:2602.23501, 2026.

\bibitem{21}
Y. Wang et al., ``Multiple Photons Enhance Quantum Machine Learning,'' \textit{npj Quantum Information}, 2026, doi: 10.1038/s41534-026-01302-2.

\bibitem{22}
H. Kim et al., ``Center Margin Loss-Based Uncertainty-Aware Fault Diagnosis for Rotating Machines to Identify Unseen Faults,'' \textit{Journal of Computational Design and Engineering}, vol. 13, no. 7, pp. 20-34, 2026, doi: 10.1093/jcde/qwag057.

\bibitem{23}
J. Li et al., ``A GCU-SAM Enhanced Transformer for Fault Diagnosis of Rotating Machinery,'' \textit{Sensors}, vol. 26, no. 15, Art. no. 4771, 2026, doi: 10.3390/s26154771.

\bibitem{24}
M. Li et al., ``MSIF-Convformer: A Novel End-to-End Fault Diagnosis Framework with Multi-Source Sensors under Strong Noise,'' \textit{Information Fusion}, vol. 129, Art. no. 104000, 2026, doi: 10.1016/j.inffus.2025.104000.

\bibitem{25}
Y. Cheng et al., ``A Local and Global Multi-Head Relation Self-Attention Network for Fault Diagnosis of Rotating Machinery under Noisy Environments,'' \textit{Applied Soft Computing}, vol. 176, Art. no. 113138, 2025, doi: 10.1016/j.asoc.2025.113138.

\bibitem{26}
L. Zhu et al., ``Robustness Enhanced Fault Diagnosis for Rotating Machinery Heterogeneous Modality Interactive Transformer,'' \textit{Proceedings of the Institution of Mechanical Engineers, Part C: Journal of Mechanical Engineering Science}, vol. 240, no. 17, pp. 6328-6347, 2026, doi: 10.1177/09544062261446736.

\bibitem{27}
X. Liu et al., ``Wavelet-Patch Embedding and Two-Stage Attention Fusion for Multi-Sensor Mechanical Fault Diagnosis,'' \textit{Structural Health Monitoring}, 2026, doi: 10.1177/14759217261479636.

\bibitem{28}
Y. Zhang et al., ``FCTransformer: An Intelligent Fault Diagnosis Method for Multi-Sensor Information Fusion Based on Fourier Convolution and Transformer,'' \textit{Mechanical Systems and Signal Processing}, vol. 249, Art. no. 114061, 2026, doi: 10.1016/j.ymssp.2026.114061.

\bibitem{29}
W. A. Smith et al., ``Rolling Element Bearing Diagnostics Using the Case Western Reserve University Data: A Benchmark Study,'' \textit{Mechanical Systems and Signal Processing}, vol. 64-65, pp. 100-131, 2015, doi: 10.1016/j.ymssp.2015.04.021.

\bibitem{30}
B. Zhang et al., ``Intelligent Bearing Fault Diagnosis Based on Open-Set Convolutional Neural Network,'' \textit{Mathematics}, vol. 10, no. 21, Art. no. 3953, 2022, doi: 10.3390/math10213953.

\bibitem{31}
J. Yan et al., ``Rotating Machinery Fault Diagnosis Based on a Novel Lightweight Convolutional Neural Network,'' \textit{PLOS ONE}, vol. 16, no. 8, Art. no. e0256287, 2021, doi: 10.1371/journal.pone.0256287.

\bibitem{32}
S. Shao et al., ``Highly Accurate Machine Fault Diagnosis Using Deep Transfer Learning,'' \textit{IEEE Transactions on Industrial Informatics}, vol. 15, no. 4, pp. 2446-2455, 2019, doi: 10.1109/TII.2018.2864759.

\bibitem{33}
P. Cao et al., ``Preprocessing-Free Gear Fault Diagnosis Using Small Datasets with Deep Convolutional Neural Network-Based Transfer Learning,'' \textit{IEEE Access}, vol. 6, pp. 26241-26253, 2018, doi: 10.1109/ACCESS.2018.2837621.

\bibitem{34}
A. Vaswani et al., ``Attention Is All You Need,'' in \textit{Advances in Neural Information Processing Systems}, vol. 30, 2017.

\bibitem{35}
W. Hoeffding, ``Probability Inequalities for Sums of Bounded Random Variables,'' \textit{Journal of the American Statistical Association}, vol. 58, no. 301, pp. 13-30, 1963, doi: 10.1080/01621459.1963.10500830.

\bibitem{36}
J.-J. He et al., ``DeepQuantum: A PyTorch-Based Software Platform for Quantum Machine Learning and Photonic Quantum Computing,'' arXiv preprint arXiv:2512.18995, 2025.

\end{thebibliography}
\end{document}